\documentclass[11pt,a4paper]{article}
\usepackage[T1]{fontenc}
\usepackage[utf8]{inputenc}
\usepackage{lmodern}
\usepackage[margin=25mm]{geometry}
\usepackage{microtype}
\usepackage{amsmath,amssymb}
\usepackage{booktabs,tabularx,longtable,array}
\usepackage{enumitem}
\usepackage{graphicx}
\usepackage{xcolor}
\usepackage{caption}
\usepackage{xurl}
\usepackage[colorlinks=true,linkcolor=blue!55!black,citecolor=blue!55!black,urlcolor=blue!55!black]{hyperref}
\hypersetup{pdftitle={Application-Oriented Evaluation of Embodied Manipulation: A Capability-Centered Review and Design Guide},pdfauthor={Yehui Yang, Zhongpu Xia, Wenrui Hu}}
\newcolumntype{Y}{>{\raggedright\arraybackslash}X}
\setlist{nosep,leftmargin=*}
\title{Application-Oriented Evaluation of Embodied Manipulation:\\A Capability-Centered Review and Design Guide}
\author{Yehui Yang, Zhongpu Xia, Wenrui Hu\\[0.5em]
  \normalsize Anyverse Dynamics, Beijing, China\\
  \normalsize Guangzhou University, Guangzhou, China}
\date{}
\begin{document}
\maketitle
\begingroup
\renewcommand{\thefootnote}{}
\footnotetext{Contact: \href{mailto:yangyehuisw@126.com}{\nolinkurl{yangyehuisw@126.com}}}
\endgroup

\begin{abstract}
A reported success rate alone does not tell us whether a robot has the capabilities required for a specific application. To interpret the score, we need to know what the test varies, what counts as success, and how results are combined. We review 18 robot manipulation benchmarks, one simulation platform, and one action-representation benchmark spanning 2019--2026. We deliberately selected examples to cover representative evaluation designs, rather than to produce a census or a random sample. We first describe where the benchmarks are run and how their tasks are organized, then examine which capability judgments their designs support and where additional tests are needed. Case studies of published evaluation rules show why it matters which attempts count, when success is measured, and whether partial progress is reported separately from task completion. Reanalyses of published scores show that changing aggregation weights can reverse some rankings even when all component scores remain unchanged. We use these findings to guide when to reuse, adapt, or build an evaluation set. We provide a five-step standard operating procedure (SOP) for checking and locking an evaluation plan before the scored run. The plan specifies the test set or sampling rules, metric definitions, and acceptance or diagnostic criteria. To make the SOP easier to apply, we release \href{https://github.com/yhyang123/embodied-eval/tree/main}{Embodied Eval}, a lightweight open-source tool that guides users through drafting an evaluation plan. The aim is to determine whether a robot meets the requirements of a specific application and, if it falls short, to identify which capabilities warrant further investigation or improvement.
\end{abstract}
\noindent\textbf{Keywords:} embodied AI; robot manipulation; capability evaluation; evaluation SOPs; benchmark design.

\section{Introduction}
Imagine a sorting robot asked to put one of two bottles in a tote. In a balanced test, a policy that always picks the bottle on the left can pick the named bottle in half the trials without following the command at all. Now present the same scene twice, name a different bottle each time, and require both first picks to be correct: the same policy passes no pair. The test has changed, not the robot. If the decision is whether to invest in further training, the two outcomes tell the team different things about what to fix. We return to this example in Section~\ref{sec:selection}.

This paper therefore treats benchmark design as an application-oriented assessment problem. Every evaluation in this paper is organized around its \emph{evaluation purpose}: the practical decision the result should inform---whether to adopt a system, which candidate to select, or what to improve next---stated as a decision rather than as a score. For each capability relevant to a use case, an evaluation protocol must connect a linked set of fields: the task and condition selection, the train/test or holdout split, the information and adaptation budget, the reset and stopping rules, the success event and measurement time, the denominator, and the component and aggregation rules used to report outcomes. The resulting evaluation should provide evidence for judging whether performance meets the requirements of the application and, if it falls short, for identifying which capabilities warrant further work. We review established manipulation benchmarks against these fields, using primary papers, official rules, pinned source files, and public score tables, supplemented by static source inspection, configuration mapping, and deterministic calculations on reported means.
Ma et al. organize vision--language--action (VLA) methods and resources~\cite{vlasurvey}. Wang et al. analyze benchmark task complexity and environment structure, including compositional generalization and long-horizon reasoning~\cite{vladata}. Zhang et al. use comparative robot evaluations to examine adaptability, efficiency, and failure modes~\cite{benchmarkingexperiences}. A neighboring audit examines shortcut solvability, statistical inference, overfitting, data dependence, and reproducibility~\cite{neighbor}. We complement these surveys and audits with a question about evaluation design: given a capability claim, how should the task set, exposure conditions, outcome definition, and reporting rule be specified so that the result supports diagnosis and the intended practical decision?

We address three questions:
\begin{enumerate}
\item What capabilities do current embodied manipulation benchmarks aim to assess, and what task variations make those capabilities observable?
\item How should we define, measure, and report outcomes so that the results are interpretable for the target capability and the decision the evaluation must inform?
\item Given the capability evidence required (Q1) and the choices for measuring and reporting it (Q2), when should we reuse an existing benchmark, extend it, or build a new test, and how should we check and lock the evaluation plan before the scored run?
\end{enumerate}

Our contributions are:
\begin{enumerate}
\item \textbf{A capability-centered assessment framework.} We organize benchmark evaluations by the capabilities they target, the task variations that expose them, and the evidence needed to interpret the result.
\item \textbf{An evaluation design and reporting guide.} We link task structure, exposure, success events, measurement boundaries, denominators, component outcomes, and aggregation rules to the target capability and evaluation purpose.
\item \textbf{A resource-selection guide and a five-step SOP.} We map evaluation goals to reusable or adaptable resources. The SOP shows how to adopt or define execution and scoring rules, then check and lock the test set or sampling rules, metrics, and acceptance criteria before the scored run.
\end{enumerate}
The review covers 18 robot manipulation benchmarks, one simulation platform, and one action-representation benchmark spanning 2019--2026. We selected representative design examples to cover different execution settings, task structures, and measurement choices. Inclusion favored an identifiable evaluation purpose, accessible task or metric definitions, and a contrast relevant to application-oriented evaluation. This purposive sample is neither a census nor a probability sample: it illustrates design choices and does not estimate their prevalence. We count named evaluation designs or versions rather than independent lineages. A derivative design enters separately when it defines a distinct evaluation setting; background pages, task suites, and repeat releases do not count as separate entries on their own. Table~\ref{tab:inventory} lists all 20 entries. Only selected cases undergo detailed rule inspection or score reanalysis.

The paper proceeds as follows. Section~\ref{sec:review} first describes the reviewed designs by execution setting and task organization, then maps them to the evidence needed for particular capability judgments. Section~\ref{sec:semantics} examines how task structure determines success events, measurement boundaries, denominators, and progress or completion outcomes; its final part treats component reporting and aggregation as part of the same design problem. Section~\ref{sec:selection} then turns this capability map and reporting guide into resource-selection decisions and a five-step procedure for locking an evaluation plan. The Discussion relates the three outputs to application-oriented diagnosis and improvement and states the boundaries relative to prior work; limitations and subsequent work follow.

\section{What Current Manipulation Benchmarks Assess}
\label{sec:review}

Choose a protocol by asking what decision it can support, not by matching a benchmark name to a capability label. We distinguish five layers throughout the paper. A \emph{resource} is a task collection, environment suite, dataset, repository, or platform. A \emph{benchmark} is a named resource used for a stated evaluation purpose. An \emph{evaluation protocol} specifies how that purpose is operationalized: the task and condition selection, train/test or holdout split, permitted information and adaptation budget, reset and stopping procedure, success event, denominator, and reporting or aggregation rule. An \emph{experiment} is one run of a specified protocol by a particular model, checkpoint, seed, and configuration; a \emph{score} is the summary produced by that experiment. These distinctions matter when a single resource supplies several benchmark settings or when later papers reuse only some of its tasks.

\subsection{Review inventory: execution settings and task organization}
Table~\ref{tab:inventory} groups the 18 manipulation benchmarks by their primary evaluation setting, not by whether their papers include any real-robot experiments. SIMPLER and The Colosseum have real-robot comparisons but their reviewed benchmark settings run in simulation; RoboDojo defines separate simulation and real-robot evaluations. RoboArena counts as an open-task benchmark because the double-blind comparison and preference reporting are specified even though evaluators choose their own tasks. ManiSkill3 is included for its reusable simulation infrastructure, and LARY for its action-representation tests, which include downstream control but target representation quality.

\begin{table}[htbp]
\centering\small
\caption{Inventory of the 20 reviewed entries. The descriptions identify task organization or evaluation emphasis; they are not mutually exclusive capability labels.}
\label{tab:inventory}
\begin{tabularx}{\linewidth}{@{}p{34mm}Y@{}}
\toprule
Entry & Task organization or evaluation emphasis \\
\midrule
\multicolumn{2}{@{}l}{\textit{Primarily simulation: 14 manipulation benchmarks}} \\
RLBench~\cite{rlbench} & Tasks, variations, and multitask or few-shot modes \\
Meta-World~\cite{metaworld} & Multitask suites and held-out goals or task types \\
CALVIN~\cite{calvin} & Continuous language-conditioned instruction chains \\
LIBERO (original)~\cite{libero} & Task suites with lifelong transfer and retention evaluation \\
SIMPLER~\cite{simpler} & Simulated task settings matched to or varied around real settings \\
RoboCasa (RSS 2024)~\cite{robocasa} & Atomic and composite kitchen tasks \\
BEHAVIOR-1K~\cite{behavior1k} & Household activities with grounded goals and progress measures \\
The Colosseum~\cite{colosseum} & RLBench tasks with single and joint environmental perturbations \\
RoboTwin 2.0~\cite{robotwin} & Bimanual tasks under clean and randomized conditions \\
RoboCasa365~\cite{rc365,rc365paper} & Kitchen tasks with seen/unseen and data-access settings \\
LIBERO-Plus~\cite{liberoplus} & Controlled perturbations of LIBERO tasks \\
LIBERO-PRO~\cite{liberopro} & LIBERO-derived tests designed to probe memorization \\
VLA-Arena~\cite{vlaarena} & Difficulty strata with task, language, and visual contrasts \\
RoboCerebra~\cite{robocerebra} & Long-horizon tasks evaluated with a hierarchical planner and controller \\
\midrule
\multicolumn{2}{@{}l}{\textit{Real robots: 3 manipulation benchmarks}} \\
RoboChallenge~\cite{robochallenge} & Centrally hosted evaluation on Table30 \\
GM-100~\cite{gm100} & Fixed task library with progress and action-quality outcomes \\
RoboArena~\cite{roboarena} & Open-task distributed pairwise policy comparisons \\
\midrule
\multicolumn{2}{@{}l}{\textit{Simulation and real robots: 1 manipulation benchmark}} \\
RoboDojo~\cite{robodojo} & Separate task sets and results by execution domain \\
\midrule
\multicolumn{2}{@{}l}{\textit{Other evaluation resources: 1 simulation platform and 1 specialist benchmark}} \\
ManiSkill3~\cite{maniskill} & Extensible simulation tasks, robots, and controllers \\
LARY~\cite{lary} & Representation tests for action semantics and downstream control \\
\bottomrule
\end{tabularx}
\end{table}

\subsection{From task organization to capability evidence}
The inventory describes what a reader can choose from; it does not establish what a score means. Table~\ref{tab:capabilities} instead starts from a proposed capability claim and asks what task contrast and outcome would support it. A narrow benchmark can be appropriate when the target is explicit.

\begin{table}[htbp]
\centering\small
\caption{Capability-centered reading framework. The final column describes what the task design and scoring rules can establish.}
\label{tab:capabilities}
\begin{tabularx}{\linewidth}{@{}p{29mm}YYp{34mm}@{}}
\toprule
Capability & Task variation that exposes it & Suitable outcome types & Claim supported when specified \\
\midrule
Basic task completion & Short-horizon, single-goal tasks with clear initial states & Binary success, with failure reason & Completion under the stated task and horizon \\
Generalization & Held-out tasks, objects, positions, scenes, or compositions, separated by axis & Per-axis success and stratified curves & Generalization along the named held-out axis \\
Long-horizon execution & State-dependent chains with controlled chain length and dependency & Prefix length plus full-chain success & Sustained execution under the chain protocol \\
Robustness & Controlled visual, spatial, language, or physical perturbations & Condition-wise success and degradation curves & Performance under the specified perturbation \\
Recovery and intervention & Injected failures or disturbances with a defined recovery opportunity & Recovery success, time, retries, and human interventions & Recovery behavior under the stated failure model \\
Efficiency and deployment fit & Matched tasks with time, action, compute, and safety budgets & Success--cost frontier and constraint violations & Performance subject to the declared resource and safety budget \\
\bottomrule
\end{tabularx}
\end{table}

The rest of the section uses the capability map in Table~\ref{tab:capabilities} to review what current protocols make measurable. It asks whether a task split, metric, and denominator are aligned with the capability named in the benchmark claim. Capability targets, task structures, and outcome types are different layers: they connect in an evaluation design but do not form one mutually exclusive taxonomy, and later tables may therefore group rows by task structure rather than by capability label.

\subsection{From capability categories to evaluation methods}
The map becomes useful only when each row is turned into an operational design pattern. Table~\ref{tab:methodology} gives the corresponding method: the contrast that should expose the capability, the protocol structure that makes the contrast interpretable, the outcome and denominator to report, and the main alternative explanation to control. These patterns specify what evidence is needed before selecting an existing benchmark or extending it.

\begin{table}[htbp]
\centering\scriptsize
\caption{Capability-specific evaluation methods. Each row is a design pattern, not a universal metric prescription.}
\label{tab:methodology}
\begin{tabularx}{\linewidth}{@{}p{22mm}p{31mm}YYp{31mm}@{}}
\toprule
Capability & Diagnostic contrast & Evaluation scheme & Outcome and denominator & Main alternative to control \\
\midrule
Basic completion & Keep the initial state and goal predicate fixed while repeating short, independently reset tasks & Single-goal episodes with a declared horizon and fixed action/interface budget & Binary success over all valid scheduled episodes; report failure reason separately & A low score may reflect perception, control, or an ambiguous goal rather than failure of the claimed capability \\
Generalization & Hold out one axis at a time: task, object, position, scene, or composition & Train/adapt on one partition and evaluate on a disjoint partition; state the adaptation budget and holdout axis & Per-axis success and matched performance drop; denominator is all valid trials in each declared split & Changing several axes together makes the target of generalization unidentified \\
Long-horizon execution & Increase chain length or state dependency while keeping atomic skills comparable & Continuous chains plus an independently reset control; stop at first failure and log failure position & Prefix distribution and full-chain success; distinguish reached-subtask counts from full-chain episodes & A prefix score can hide inability to complete the delivered task \\
Robustness & Compare matched clean and perturbed trials, varying one named perturbation at a time & Paired or balanced clean/perturbed conditions with perturbation magnitude and seed recorded & Condition-wise success and relative degradation over all valid trials per condition & A mixed perturbation can be mistaken for robustness to any one factor \\
Recovery & Present a predefined failure and provide a fixed opportunity to recover & Failure-injection episodes with a declared recovery window, retry budget, and intervention policy & Recovery success over trials receiving the recovery opportunity; add recovery time and intervention cost & Naturally occurring failures differ across policies and do not share a denominator \\
Efficiency and safety & Hold the task success requirement fixed while changing resource or safety constraints & Matched evaluations under time, action, compute, and intervention budgets & Success--cost frontier plus time, actions, compute, and violations; retain success as a separate outcome & An unexplained weighted total can trade away completion or safety \\
Sim--real transfer & Hold task and target fixed while changing execution domain & Matched simulation/real task pairs with the same success predicate and controller assumptions & Transfer gap or relative ordering for paired tasks; denominator is the matched pair set & Relative sim--real correspondence is not a deployment success probability \\
Partial progress & Vary the number and dependency of meaningful subgoals in a long activity & Log intermediate states and score both progress and final delivery at a declared time & Partial satisfaction over eligible goals plus full-episode completion; denominators must be stated separately & Progress can be mistaken for complete task accomplishment \\
\bottomrule
\end{tabularx}
\end{table}

The table provides the evidence needed for the resource-selection step in Section~\ref{sec:selection}; it is not itself a resource-selection decision. The later SOP workflow applies the reuse, extension, or new-construction rule of Section~\ref{sec:selection} after the target contrast and required fields have been specified.

\subsection{Mapping the reviewed benchmarks onto the framework}
The reviewed resources and protocol instances can be mapped onto the capability-centered framework of Table~\ref{tab:capabilities}, but not every mapping has the same strength. A benchmark may provide a direct test of one capability, a useful component for another, or only a resource from which a new protocol could be built. Table~\ref{tab:benchmarkmap} records this distinction: ``directly supports'' means the published protocol contains the relevant contrast and outcome; ``adaptable to'' means the resource is useful but an additional split, condition, or log is needed; the third column states what the inspected evidence leaves missing or unresolved.

\begin{table}[htbp]
\centering\scriptsize
\caption{Mapping selected resources and protocol instances to the capability-centered assessment framework. The mapping records what the inspected protocol supports and what an extension would add.}
\label{tab:benchmarkmap}
\begin{tabularx}{\linewidth}{@{}p{25mm}p{22mm}p{23mm}YY@{}}
\toprule
Benchmark & Directly supports & Adaptable to & What is missing or limiting & Why the mapping helps \\
\midrule
LIBERO original & Transfer/retention in its original lifelong protocol & Task, object, position, and composition holdouts in later task panels & Later multitask scores do not automatically preserve the original transfer question; exposure and adaptation must be recovered & Separates the resource from the specific generalization protocol \\
CALVIN & State-dependent long-horizon execution & Failure-position and robustness analyses if conditions are added & Prefix completion is conditional on reaching later instructions; recovery and efficiency are not isolated by default & Prevents a chain score from being read as independent task success \\
SIMPLER & Relative sim--real correspondence for tested policies and settings & Controlled robustness or efficiency studies within matched settings & It does not by itself measure general deployment, recovery, or broad capability; variants and input interfaces require care & Keeps correspondence, transfer gap, and deployment success distinct \\
RoboCasa RSS2024 & Everyday kitchen-task completion and task/data scaling & Long-horizon, partial-progress, and efficiency protocols on its task families & Resource size exceeds the inspected evaluated subset; additional stage logs and matched budgets are needed & Shows how a task library can be reused without treating its full size as coverage \\
RoboTwin 2.0 & Condition sensitivity through clean/randomized component scores & Robustness and aggregation analyses; efficiency if budgets are paired & Public records are not automatically checkpoint- or budget-matched, and randomization is not a single-factor perturbation & Makes condition-wise reporting and aggregation targets explicit \\
BEHAVIOR-1K & Household activity progress under grounded goal options & Full-completion, recovery, and intervention studies with episode-level implementation details & Partial-goal semantics, initial state, and score-linked implementation must be specified before completion claims & Demonstrates why progress and complete delivery need separate outcomes \\
RoboCasa365 & Restricted-data multitask and seen/unseen kitchen settings & Generalization and adaptation-budget studies across its declared splits & Live page and distinct exposure settings should not be collapsed into one total; original provenance is limited & Makes training exposure part of the evaluation object \\
RLBench / Meta-World & Selected task or variation generalization modes & Axis-isolated holdouts and few-shot adaptation studies & A platform supports multiple protocols; task identity, demonstrations, and adaptation must be tied to the result & Keeps the generalization target explicit \\
The Colosseum & Single-axis and joint environmental perturbations on RLBench tasks & Application-specific stress tests with selected factors & Compare each axis on its applicable task subset; joint scores do not isolate individual factors & Separates sensitivity to one change from performance under combined changes \\
ManiSkill3 & Extensible platform for tasks, controllers, and evaluation & Capability-specific protocols with explicit task and metric fields & Platform-level availability does not define one common split or success rule & Provides a reusable substrate, not a single capability score \\
\bottomrule
\end{tabularx}
\end{table}

This mapping is more informative than assigning one capability label to each benchmark. Most resources are multi-purpose: CALVIN can be extended for robustness but is directly informative about chained execution; RoboTwin can expose condition sensitivity but does not automatically isolate one perturbation; BEHAVIOR can support progress measurement but does not automatically establish complete household competence. The framework therefore improves the review only if it preserves the mapping's strength and missing fields rather than forcing every benchmark into a complete row.

The mapping describes support for particular claims, not an overall ranking of benchmarks. The appendix records source and inspection limits by entry (Table~\ref{tab:temporal}); the score reanalyses in Section~\ref{sec:semantics} use only the explicitly identified tables, not a pool of scores from the inventory.

For practical selection, the review recommends choosing a resource by the capability target rather than by overall benchmark reputation. Table~\ref{tab:selection} is a compact triage map; the executable fields and reuse, extension, or new-construction decision are specified later in Section~\ref{sec:selection}.

\begin{table}[htbp]
\centering\scriptsize
\caption{Capability-to-resource triage. This compact map identifies where to start and the main field to verify; it complements the capability-specific design patterns in Table~\ref{tab:sops} and the design steps in Table~\ref{tab:sopsteps}.}
\label{tab:selection}
\begin{tabularx}{\linewidth}{@{}p{28mm}p{31mm}Y@{}}
\toprule
Target capability & Starting resource & Main field to verify or add \\
\midrule
Short single-goal completion & LIBERO short tasks; RoboCasa atomic tasks; RLBench single tasks & Verify a clear binary predicate and declared horizon; add failure and safety logs \\
Instruction grounding & LIBERO or RoboCasa with target/position swaps & Add balanced counterfactual scenes and record object selection; do not use final success alone \\
Single-axis generalization & LIBERO transfer; RLBench; Meta-World; RoboCasa365 & Verify one named holdout axis and record exposure/adaptation; do not change several axes \\
Long-horizon execution & CALVIN; RoboCasa composite tasks; BEHAVIOR activities & Retain prefix/progress and full-delivery outcomes with separate denominators \\
Robustness & The Colosseum~\cite{colosseum}; LIBERO-Plus; RoboTwin; VLA-Arena & Compare each named perturbation with the baseline on the same applicable tasks; report joint perturbations separately \\
Recovery & CALVIN or BEHAVIOR as an extension & Add standardized failure injection, recovery opportunity, and a separate denominator \\
Efficiency and safety & RoboCasa; BEHAVIOR; real-robot protocols & Add time, action, compute, safety, and intervention fields; retain success separately \\
Sim--real transfer & SIMPLER; RoboDojo & Match tasks, predicates, interfaces, and budgets; report correspondence separately \\
\bottomrule
\end{tabularx}
\end{table}

The evidence was assembled from primary papers, appendices, official rules, pinned source files, and public score tables. The research target cutoff was November~18, 2026; targeted retrieval and verification continued through November~21, while the consolidated temporal register in Table~\ref{tab:temporal} was re-observed on November~23. First-public dates, inspected versions, experiment dates, source-declared updates, and retrieval dates are kept separate. A live page or current repository version does not prove that it was used to produce an earlier score. We distinguish source statements, directly inspected facts, independent arithmetic, interpretation, and recommendations; unresolved fields remain unresolved.

The analyses below draw on source inspection, configuration mapping, and calculations using published scores. A comparison is treated as directly interpretable only when its checkpoint, training and adaptation exposure, input and action interface, evaluation budget, selection rule, metric, and denominator are sufficiently aligned. Matching only a benchmark name or a broad metadata label is not enough. With rounded public means, we report arithmetic and sensitivity rather than episode-level uncertainty, significance, or causal effects.

\subsection{Task and data organization}
Table~\ref{tab:review} summarizes task and data boundaries for selected settings inspected in more detail. Here ``protocol'' refers to the concrete evaluation procedure associated with each row, not simply to the benchmark or resource name. Counts are attributed to the inspected papers or official material unless explicitly identified as independent static counts. Resource size and evaluated coverage are separated: a repository of many activity definitions need not imply that an algorithm was evaluated on all of them.

\begin{table}[htbp]
\centering\small
\caption{Selected benchmark protocol instances: original purpose, resource unit, and evaluation boundary. Counts are source reports, not an independent census. Artifact dates are listed in Table~\protect\ref{tab:temporal} in the appendix.}
\label{tab:review}
\begin{tabularx}{\linewidth}{@{}p{27mm}>{\hsize=.85\hsize\linewidth=\hsize}Y>{\hsize=1.15\hsize\linewidth=\hsize}Y@{}}
\toprule
Protocol & Purpose and organization & Data or evaluation boundary \\
\midrule
LIBERO original~\cite{libero} & Lifelong imitation and knowledge transfer; four suites and 130 tasks & 50 demonstrations per task; original transfer/retention evaluation differs from later multitask VLA success tables \\
CALVIN~\cite{calvin} & Language-conditioned execution of five-instruction chains using 34 skills & Four related environments; play data and sparsely annotated language; split and chained state dependence matter \\
SIMPLER~\cite{simpler} & Simulation as a proxy for relative real-policy performance & Google/WidowX settings; Visual Matching and Variant Aggregation; aliases and variants are not independent task counts \\
RoboCasa RSS2024~\cite{robocasa} & Everyday kitchen-task and data scaling; 100 task definitions & Inspected atomic evaluation: 24 tasks; composite evaluation: five; definitions do not equal evaluated coverage \\
RoboTwin 2.0~\cite{robotwin} & Bimanual data generation and policy evaluation on 50 tasks & Clean/randomized conditions; pinned public table has 36 complete task-score records; generation and policy success differ \\
BEHAVIOR-1K original~\cite{behavior1k} & Human-centered household activity definitions; 1,000 activities & Survey plus feasibility filtering; inspected principal policy experiments concern three activities, not all definitions \\
RoboCasa365 protocol~\cite{rc365} & Restricted-data multitask leaderboard with 50 target tasks & 18 atomic seen, 16 composite seen, 16 composite unseen; pretraining-kitchen and target-kitchen adaptation protocols differ \\
\bottomrule
\end{tabularx}
\end{table}

The retained context lineages and page-defined BEHAVIOR units were also checked for first-public and latest-observed dates, recorded in the consolidated register in Appendix~\ref{app:reproduce}. First-public dates come from arXiv submission histories or are marked unresolved when the official source provides none. An observation date records when an artifact last changed at least; it is never a result, experiment, or score date, and it does not establish what earlier scores were computed from.

\subsection{What different task contrasts can establish}
We now compare designs by the inference each contrast supports. Table~\ref{tab:review} provides the task counts and coverage boundaries for the settings inspected in more detail.

\subsubsection{Transfer and generalization claims: LIBERO and RoboCasa365}
LIBERO was introduced to study lifelong imitation learning and knowledge transfer, not simply to rank policies by an average success rate. Its four suites contain 130 tasks, and the original analysis reports forward transfer, negative backward transfer, and area-under-the-curve measures~\cite{libero}. Later studies often report suite-level multitask success on the same tasks; those results answer a narrower question about completing selected tasks under a specified training setup, not the original transfer analysis. RoboCasa365 makes the exposure side explicit: its leaderboard separates pretraining-kitchen, target-kitchen, seen, and unseen settings~\cite{rc365}, so a single total can combine distinct evaluation questions unless the split and data access are reported alongside it. In both cases, the generalization claim is only as strong as the declared holdout and adaptation budget.

\subsubsection{Chained execution and partial progress: CALVIN and BEHAVIOR-1K}
CALVIN evaluates whether a policy can follow five language instructions while continuing from the physical state left by the previous one~\cite{calvin}. Its main outcome is the completed prefix length: completing the fourth instruction requires having completed the first three, so the score is evidence about chained execution, not an average of five independently reset tasks. BEHAVIOR-1K starts from household activities identified through a human preference survey with feasibility filtering~\cite{behavior1k}; its grounded goal representation can report partial satisfaction of an activity, which is informative for long tasks but has a different interpretation from binary completion. Both protocols measure progress within a structured activity; neither progress measure is automatically a delivery measure, and Section~\ref{sec:semantics} examines their scoring semantics in detail.

\subsubsection{Condition sensitivity and sim--real correspondence: RoboTwin and SIMPLER}
RoboTwin 2.0 evaluates bimanual policies under clean and randomized conditions~\cite{robotwin}; the split makes it possible to ask how a model behaves when task conditions change, which is why its public component scores feed the aggregation check in Section~\ref{sec:aggregation}. The records are not automatically checkpoint- or budget-matched. SIMPLER asks a different comparative question: whether simulation preserves the relative ordering of policies observed on selected real-robot settings~\cite{simpler}. Its object is relative correspondence for the tested policies and settings, not general deployment success; aliases and variants in the source are not independent capabilities.

\subsubsection{Task libraries and evaluated coverage: RoboCasa}
RoboCasa focuses on everyday kitchen activities and the relationship between task diversity, demonstrations, and policy performance~\cite{robocasa}. The resource defines 100 task types, but the inspected evaluation covers 24 atomic tasks and five composite tasks. The size of a task library describes what the benchmark can support; the score in a particular experiment describes only the tasks, demonstrations, and evaluation mode actually used.

RoboCerebra adds a hierarchical planner/controller setting to study planning, memory, and reflection in long tasks~\cite{robocerebra}. A result in that setting concerns the tested combination of planner and controller; it is not a stand-alone estimate of either module's deployment performance. LARY deliberately changes the object of measurement to the action representation, using semantic and downstream control tests~\cite{lary}. These are useful for diagnosing representations, not for accepting a complete manipulation system.

\subsection{Generalization modes already provided by existing designs}
RLBench distinguishes tasks, variations, and episodes~\cite{rlbench}. Its original few-shot challenge holds out tasks and supplies a specified demonstration budget before new-episode evaluation, whereas multitask evaluation permits training on the task set and tests new instances of trained tasks. The original few-shot protocol requests 1-, 5-, and 20-shot results. These settings do not measure the same generalization object.

Meta-World also provides explicit alternatives~\cite{metaworld}. MT10/MT50 concern multitask learning with task identity, not new-task generalization. ML1 tests positional generalization/adaptation within a task type; ML10/ML45 include held-out task types. Task identity, target information, positions, and adaptation must be resolved for the particular mode and result rather than inherited from another setting.

ManiSkill3 is an extensible platform with task-specific observations, controllers, data, and evaluations~\cite{maniskill}. Local experimental choices in its appendices, including demonstration budgets or training partial resets, do not define a platform-wide test split or final success rule.

For controlled condition changes, LIBERO-Plus and LIBERO-PRO define tests on LIBERO-derived tasks, while VLA-Arena separates difficulty strata from training exposure and adds language and visual probes~\cite{liberoplus,liberopro,vlaarena}. Such tests support claims about the named changes and declared exposure rather than a general claim that policies cannot exploit shortcuts.

The Colosseum~\cite{colosseum}, an environmental generalization benchmark, extends 20 RLBench manipulation tasks with 14 environmental perturbation axes, including lighting, distractors, camera pose, and physical properties. Its single-axis tests compare each perturbation with the baseline on the same subset of tasks to which that perturbation applies. Its joint-perturbation condition instead asks how policies perform when applicable factors change together; it does not identify which factor accounts for a drop. The design therefore supports two distinct questions: which changes expose a weakness, and how well does the system perform when changes co-occur? The paper's real-robot comparison covers four tasks with separately trained simulation and real-robot policies, rather than direct transfer of the same policy.

These examples show that existing benchmarks and platforms can support different generalization questions. A published result should be interpreted in terms of the specific test condition, task subset, and training or adaptation budget used to produce it.

\subsection{Later use need not reproduce an original mode}
A targeted case from the CLAR representation-learning study maps a later paper's custom task panels and interfaces to the original resource descriptions~\cite{clar}. Its 15-task Meta-World panel is not a full MT10 or MT50 panel. Its four-task RLBench downstream setup uses a front view and waypoint keyframes, while demonstration and support/test details are insufficient to assign the original few-shot budget. Nine listed pretraining task names have no exact overlap with four downstream names, but literal non-overlap does not establish semantic disjointness or full training-data isolation.

The comparison maps eight fields, identifying panel/interface nonidentity and an explicit viewpoint-change axis while leaving training exposure, adaptation, success implementation, and selection unresolved. This is one purposive case, not an estimate of protocol drift. A custom subset may serve a legitimate purpose; nonidentity alone does not prove that the complete generalization target has changed.

Published tables also mix provenance. For example, inspected Video Prediction Policy (VPP) descriptions distinguish copied prior CALVIN scores from baselines run with official implementations~\cite{vpp}; EfficientVLA reports its own SIMPLER VM/VA evaluation but does not resolve every baseline's rerun status~\cite{efficientvla}. A table row is consequently not automatically a new independent experiment.

\subsection{Fixed panels, open tasks, and separate execution domains}
\label{sec:recent}
Where trials take place is distinct from how evidence is collected. RoboChallenge runs a common task panel at a central facility; RoboArena instead standardizes double-blind comparisons while letting sites choose tasks. The former can characterize performance on its declared panel, whereas the latter estimates relative preference over the sampled comparisons, not an absolute success rate for a named deployment. GM-100 supplies a fixed task library with both complete and partial outcomes, but those outcomes should not be exchanged for one another. RoboDojo reports outcomes separately for its simulation and physical tasks. Appendix~\ref{app:reproduce} records which sources were inspected (Tables~\ref{tab:temporal} and~\ref{tab:recent}); these examples do not establish the comparative effectiveness of the designs.

RoboDojo illustrates the need for separate evaluation settings. In the inspected first-round tables, the top simulation policy (Hy-Embodied-0.5-VLA) has an open-dimension average of 8.80\%, whereas the top real-world entry ($\pi_{0.5}$) has an overall average of 12.8; they are not the same model. The strongest listed policy reaches 1.67\% on the open-vocabulary simulation dimension, while human teleoperators average 76.03\% on the simulation benchmark. The tables show why separate evaluation settings are worth reporting. The different leaders cannot be attributed to reweighting or to a sim-to-real effect alone, because the tasks and scoring rules are not held fixed. Section~\ref{sec:aggregation} addresses a narrower question by holding the published component scores fixed and changing only their weights.

The newer designs add contrasts and outcomes that some earlier settings did not provide, but the cases reviewed here do not establish how much those changes improve capability measurement. A ranking still requires a named evaluation object, a success event, a denominator, and an aggregation rule. Older families also still dominate reported practice: in the inspected May~2026 snapshot of the Awesome-WAM (World Action Models) leaderboard, LIBERO has 748 records, CALVIN 373, SIMPLER 363, and RoboTwin v2 176, compared with 71 for LIBERO-Plus and 17 for LIBERO-PRO. Designing better evaluations and interpreting the existing body of scores are therefore both live tasks.

\section{Designing Interpretable Evaluation Outcomes}
\label{sec:semantics}

\begin{figure}[htbp]
\centering
\includegraphics[width=\linewidth]{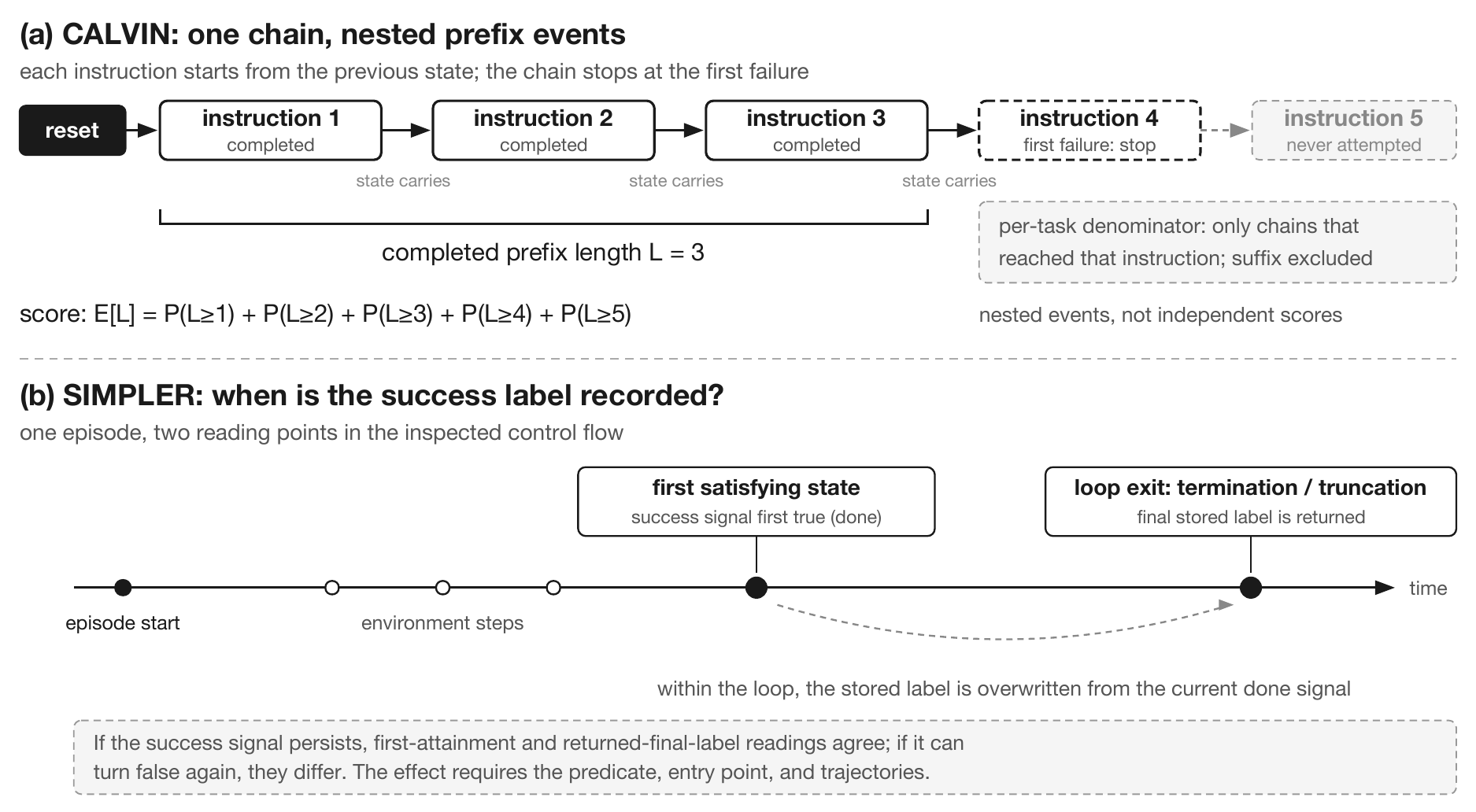}
\caption{Two reading distinctions behind a ``success'' percentage. (a) A CALVIN chain continues from the previous state and stops at the first failure, so the prefix events are nested and per-task denominators are conditional on reaching the instruction (Section~\ref{sec:calvin}). (b) In the inspected SIMPLER control flow, the stored success label is overwritten within the loop and the final label is returned, so first-attainment and returned-label readings can differ (Section~\ref{sec:simpler}). Both panels describe inspected source behavior, not a demonstrated score discrepancy.}
\label{fig:semantics}
\end{figure}

A percentage called ``success'' can summarize very different events. Did the robot complete an independently reset task? Did it complete a chain until the first failure? Was success recorded at the first satisfying state or at the final state? Were partially satisfied goals counted? This section separates two layers of interpretation. The first three cases ask what a single score counts: which trials enter the denominator (CALVIN), when the outcome is recorded (SIMPLER), and whether the outcome represents progress or completion (BEHAVIOR). The final part asks what a comparison of scores means when components are aggregated: even with every component fixed, changing weights can change the ranking. For each case, we first describe the event in ordinary terms, then record what the inspected source establishes. Figure~\ref{fig:semantics} previews the first two distinctions: a CALVIN chain score counts nested prefix events, and a SIMPLER label depends on when it is read.

\subsection{Interfaces, metrics, and units}
The environment's available signals, the protocol's permitted signals, and the policy's actual inputs are different layers. Similarly, a policy output, controller conversion, and executed command are distinct parts of an evaluation protocol.

Table~\ref{tab:metrics} distinguishes metric objects by the task structures and measurement boundaries they represent. Prefix completion describes continuous chained execution; partial satisfaction describes progress in a long activity; binary success describes completion under a specified predicate and horizon.

\begin{table}[htbp]
\centering\small
\caption{Metric objects are not interchangeable merely because they are described as success or expressed as percentages.}
\label{tab:metrics}
\begin{tabularx}{\linewidth}{@{}p{28mm}YY@{}}
\toprule
Object & Interpretation & Required boundary \\
\midrule
Independent task success & Binary completion under a specified initialization and horizon & Predicate, sampling, trials, reset and failure handling \\
CALVIN chain prefix & $P(L\geq k)$ for chain completion length $L$; mean length summarizes survived prefixes & First-failure stopping and state continuation; reached-task statistics are conditional \\
Grounded goal satisfaction & Fraction of satisfied literals within eligible goal options & Grounding, option-specific denominator, initial baseline, and evaluation time \\
Condition/suite average & Weighted expectation of reported component point estimates & Component set and weights; changing weights changes the aggregation target \\
Sim-to-real correspondence & Relative agreement for tested policies and settings & Pairing and domain coverage; not general deployment success probability \\
\bottomrule
\end{tabularx}
\end{table}

Training demonstrations, play interactions, synthetic trajectories, and adaptation examples are not exchangeable supervision units. A uniform label such as zero-shot or unseen also requires clarification of whether positions, objects, task types, combinations, or scenes were held out, and whether adaptation is allowed.

\subsection{CALVIN: success means completing a chain prefix}
\label{sec:calvin}
CALVIN is designed to test continuous execution, so the next instruction begins from the state left by the previous one. In the pinned source version (parent commit \texttt{fa03f01f19c65920e18cf37398a9ce859274af76}; environment submodule \texttt{1431a46bd36bde5903fb6345e68b5ccc30def666}), the environment is reset at the beginning of a chain, not between every instruction. The policy receives a reset callback for each subtask, each subtask allows at most 360 actions, and the chain stops at the first failure. The oracle checks the current state against the subtask goal and accepts the first satisfying step. This is a source-version audit and is not evidence that every published CALVIN score used the same bytes or the same policy reset behavior.

Let $L\in\{0,\ldots,5\}$ be the number of instructions completed in a five-instruction chain. The resulting score is not five independent task scores:
\begin{equation}
\mathbb{E}[L]=\sum_{k=1}^{5}P(L\geq k).
\label{eq:prefix}
\end{equation}
The five prefix events in Equation~\eqref{eq:prefix} are nested: a chain cannot reach the fourth instruction without completing the first three. Per-task logging therefore includes only attempts that reached that instruction and the first failed attempt; an unattempted suffix is not added to its denominator. The resulting quantity is conditional on being reached in the chain process, not an independently reset success rate.

The inspected chain-construction specification contains 192 symbolic initial states; allocating 1,000 sequences gives six slots to 40 states and five to 152. This allocation check does not establish equal task frequency or the physical feasibility of every sampled chain. The value of the audit is interpretive: it tells us how to read the score, not whether the metric is defective.

\subsection{SIMPLER: entry-point stopping and returned success}
\label{sec:simpler}
The inspected SIMPLER official source version is commit \nolinkurl{eddb5690749a1e34267807c0f7b5eede323918d7}, obtained after the research cutoff. Independent static counting yields 25 environment aliases referring to 20 distinct environment IDs. Neither count is an independent inventory of goals or capabilities.

The advanced evaluator continues while neither policy-predicted termination nor truncation holds. Within the loop, the stored success label is overwritten from the current environment \texttt{done} signal; the final label is returned. A README example instead stops on \texttt{done} or truncation. For non-final subtasks, policy termination can advance the subtask before another environment step. These are observable control-flow distinctions.

They do not establish a score discrepancy. If the environment success signal persists, or the termination events coincide, first-attainment and returned-final-label results can agree. The sign and size of any score effect require the success predicate, actual entry point, and score-linked trajectories. The inspected current source is not substituted for a historical result's runtime.

A Bridge example configures 24 attempts for each of four tasks, 96 in total, at 5~Hz control and 500~Hz simulation; three tasks have a 60-step horizon and the eggplant-in-basket task 120. These are configured sweeps, not completed trials or denominators for the Google VM/VA results, and they must not be used to fill an unrelated experiment's missing budget.

\subsection{BEHAVIOR: goal options and partial satisfaction}
BEHAVIOR-1K's original Appendix F.5 cites an earlier BEHAVIOR definition for $Q$~\cite{behavior1k,behavior}. The official earlier paper, Section~6, PDF page~6, defines progress by grounded goal options. Its supplement, Section~A.3.2, PDF page~7, explains instance-level expansion of operators and quantifiers into conjunctive literal options. A literal can be an atomic condition or its negation.

For the set of eligible grounded goal options $\mathcal{C}$,
\begin{equation}
Q(s)=\max_{C_i\in\mathcal{C}}
\frac{|\{l\in C_i:l(s)=\mathrm{True}\}|}{|C_i|}.
\label{eq:q}
\end{equation}
The denominator is the literal count \emph{within each option}; options are not pooled into one global denominator. The maximum is across goal options, not across time. Activity volume, defined using the shortest flattened option, is not a common denominator replacing $|C_i|$.

Equation~\eqref{eq:q} contains no subtraction of $Q(s_0)$ and no normalization by $1-Q(s_0)$. Thus, under that definition, a goal literal already true initially and still true at the scoring state contributes. This formula-level implication does not establish nonzero initial scores in actual BEHAVIOR-1K episodes or prove a faulty metric. The lazy expansion of goal requirements is not evidence that initially satisfied literals are deleted.

Three levels remain separate: the earlier mathematical definition, BEHAVIOR-1K's citation of it, and the implementation used for a reported score. The first two are located; the score-linked code version, actual initial baseline, goal expansion, evaluation time, horizon, trial denominator, and error-bar interpretation remain unresolved. Later challenge formulas are not used to fill these fields retroactively.

\subsection{Design choices that follow from the cases}
These cases lead to three design choices. To assess an isolated skill, use independent resets rather than treating reached steps in a CALVIN chain as interchangeable trials; retain full-chain completion if delivery is the decision. For an unstable goal state, specify whether success means first attainment or holding the goal at the scoring boundary, as the SIMPLER example illustrates. If intermediate progress matters, record it separately from complete delivery, rather than treating a BEHAVIOR-style progress fraction as a delivery rate. The next question is how to combine outcomes once each component has been defined.

\subsection{Reporting components and aggregation}
\label{sec:aggregation}

A protocol may report several meaningful components and then summarize them in one number. That changing weights can change a ranking is mathematically expected, not a defect; the reporting rule should keep component outcomes visible, state their units and denominators, and identify the target represented by the aggregate. The public RoboTwin and four-suite tables provide an auxiliary check of this reporting rule.

\subsubsection{RoboTwin data and comparison eligibility}
The analysis uses the complete pinned official JSON retrieved November~18, with source-declared update November~15. It contains 36 records and aligned means for 50 tasks under clean and randomized conditions. The SHA-256 is recorded in Appendix~\ref{app:reproduce}; incomplete or inconsistent vectors trigger failure rather than silent exclusion. To avoid mixing obviously different settings, comparisons require the same reported training setting and observed-depth flag. This is a coarse metadata filter, not checkpoint or evaluation-budget parity.

The four strata contain 29, 2, 4, and 1 records, yielding $\binom{29}{2}+\binom{2}{2}+\binom{4}{2}=413$ unordered pairs. These pairs reuse records and tasks, so 413 is not an independent sample size. The clean/randomized contrast is a contrast between reported means, not paired episode outcomes. In the inspected presets, randomization also changes instruction conditions, so the analysis does not interpret it as a purely visual perturbation.

\subsubsection{A simple weight question}
Let $\Delta_c$ and $\Delta_r$ denote the difference between two records' task-averaged clean and randomized scores. If $w$ is the fraction assigned to the randomized condition, the difference between their weighted averages is
\begin{equation}
\Delta(w)=(1-w)\Delta_c+w\Delta_r.
\label{eq:weights}
\end{equation}
By Equation~\eqref{eq:weights}, strict reversal over $w\in[0,1]$ occurs exactly when $\Delta_c\Delta_r<0$. The tie threshold is
\begin{equation}
w^*=\frac{\Delta_c}{\Delta_c-\Delta_r}.
\end{equation}
For a restricted interval $[a,b]$, strict reversal requires $\Delta(a)\Delta(b)<0$; an endpoint tie is not counted as a strict reversal. If one record weakly dominates on both condition means and the two means are not identical, nonnegative mixtures cannot reverse its ordering. This is dominance at the \emph{two-condition mean} level, not dominance on every task.

We analyze the full interval $[0,1]$ and the illustrative restricted interval $[0.25,0.75]$. Neither interval is estimated from a deployment distribution. Internal calculations use exact rational representations of published numeric strings, not reconstructed success counts or an assumed rounding interval. Table~\ref{tab:rtresults} summarizes the counts.

\begin{table}[htbp]
\centering\small
\caption{Can changing the weight on randomized conditions reverse the ordering of two RoboTwin entries? The remaining weight goes to the clean condition. Counts are from one fixed leaderboard snapshot. Pairs are formed within groups defined by reported training setting and depth input. Pairs can share entries, so these are descriptive counts, not independent trials.}
\label{tab:rtresults}
\begin{tabularx}{\linewidth}{@{}YrY@{}}
\toprule
What is checked & Count / total & How to read it \\
\midrule
\multicolumn{3}{@{}l}{\textit{Between entries: 413 eligible pairs}} \\
Ordering can flip, randomized weight 0--100\% & 79 / 413 & Each entry leads in one condition. Only a strict change in who leads counts. \\
Ordering can flip, randomized weight 25--75\% & 30 / 413 & A subset of the same 79 pairs, not an additional count. \\
Same entry leads or ties in both conditions, and leads in at least one & 334 / 413 & None can flip. Together with the 79 in the first row, this accounts for all 413 pairs. \\
\midrule
\multicolumn{3}{@{}l}{\textit{Within an entry: 36 leaderboard entries}} \\
Randomized score rises on some tasks and falls on others & 21 / 36 & A single mean can hide gains on some tasks and losses on others. \\
Dropping one task can reverse the direction of the mean change & 0 / 36 & No entry changes from an overall gain to a loss, or vice versa. This does not test the ranking between entries. \\
\bottomrule
\end{tabularx}
\end{table}

All 79 pairs that can reverse, including the 30 that can still reverse within the narrower interval, come from the same 29-entry group (co-training with no observed depth input). No pair ties on both condition means, so $79+334=413$. The reduction from 79 to 30 shows why any claim about sensitivity must state which weights were allowed.

Table~\ref{tab:rtresults} summarizes all 413 eligible pairs. The 36 leaderboard rows used to form them are listed in Table~\ref{tab:rtentries} in the appendix. To see how a reversal arises, one reported pair has a clean-condition difference of $+14.70$ percentage points and a randomized-condition difference of $-26.12$ percentage points. With both means held fixed, the pair ties at $w=735/2041$ (about 36\%), and the ordering flips across that threshold. This pair illustrates the calculation; the conclusions about the snapshot use the full enumeration.

\subsubsection{What the reporting check illustrates}
The point is not that weight changes are surprising. It is that a reader cannot interpret a total score without knowing which components it combines and what target the combination represents. In this auxiliary check, 79 of 413 pairs reverse over the full interval, 30 over a restricted interval, and 334 show two-condition mean dominance; these counts describe the inspected table rather than a general property of leaderboards.

The task-level condition contrast provides a companion check. For one record, let $d_t$ be randomized minus clean score on task $t$. Mixed signs occur in 21 of 36 records, so the condition change does not affect every task in the same direction. Deleting each task in turn does not strictly reverse any record's average condition-contrast sign. This is a stability check within each record, not a leave-one-task test of every pairwise model ranking; the two checks answer different questions.

The sensitivity checks in Appendix~\ref{app:reproduce} do not change the reporting implication: show the components, and state the deployment assumptions or decision priorities behind any weights.

\subsubsection{A second example: four LIBERO suites}
The same question can be asked without the clean/randomized split. A fixed OpenVLA-OFT v2 table reports seven rows and four LIBERO suite scores for a single-third-person-image plus language group with modified training data~\cite{oft}. Among the 21 unordered comparisons, six mixed-suite-advantage pairs have each method ahead on at least one suite, and in the 15 suite-dominance pairs one method leads across all four suites. The table is useful for studying aggregation, but its grouping does not prove identical checkpoints, independent baseline reruns, or complete protocol parity.

For component differences $d_j$ and nonnegative weights $p_j$ summing to one,
\begin{equation}
\Delta(p)=\sum_jp_jd_j,\qquad
\min_{p}\Delta(p)=\min_jd_j,\quad
\max_{p}\Delta(p)=\max_jd_j.
\end{equation}
For the reported Diffusion Policy minus Octo example, the suite differences (pp) are \[ [-0.6,\ 6.8,\ -16.3,\ -0.6]. \] The equal-weight difference is $-2.675$~pp and the full-simplex range is $[-16.3,6.8]$~pp. Suite-level dominance is not task-level dominance.

The output additionally evaluates a conditional nearest-one-decimal rounding bound of $\pm0.05$~pp per score and $\pm0.1$~pp per difference. This is not rollout uncertainty or a statistical confidence interval. Likewise, changing weights changes the aggregation target; significance concerns uncertainty for an identified target and requires suitable outcome structure. The cases support explicit components and weights, not a claim that equal weighting is wrong or that benchmarks lack reliability.

\section{Selecting Resources and Locking an Evaluation Plan}
\label{sec:selection}

Start with the practical decision, the capability it depends on, and the mistake the test must rule out. Section~\ref{sec:review} supplies the task contrast and candidate resources; Section~\ref{sec:semantics} supplies the rules for defining success, counting trials, and reporting or combining outcomes. Reuse a design only when it meets both sets of requirements; otherwise adapt it or build a new test. The SOP turns those choices into a plan that is checked and locked before scored trials begin.

\subsection{Set the evaluation question and contrast}
State what the evaluation will inform, what the robot must do, and what a high score could otherwise hide. Then specify the comparison that distinguishes the two explanations and the observations it requires. For instruction grounding, changing the named object while keeping the scene fixed can distinguish instruction following from a preference for one side. For generalization, choose the holdout axis to match the claim: a new arrangement of familiar objects is not a new-object test.

\subsection{Choose the resource and check what it can measure}
Start from either a capability or a task. In both cases, use the required contrast and observations to screen candidate resources. \textbf{Reuse} a protocol as published when the official tasks, settings, and outputs suffice; adopt their rules by reference, recording the exact version and track. \textbf{Extend} a resource when its tasks are suitable but a contrast or observation is missing; document the change and report the extended result separately unless equivalence has been established. \textbf{Build} a new test when the available tasks or interface do not represent the target behavior. A candidate pool may be an existing suite or a set of eligible scenes and assets; building a new pool is not mandatory. Specify permitted training and adaptation, and protect the relevant holdouts before any training or selection that could expose them. Record unverifiable prior exposure as unknown rather than claiming a clean split.

\paragraph{Capability-first example: a voice-commanded sorting pilot.} A startup piloting a station that sorts items into totes on voice command (``put the amber bottle in the left tote'') must screen a candidate checkpoint before investing in full-task fine-tuning: does it follow the referred item, or grasp whichever is easier? Present paired trials from the same scene with two similar items in reach, changing only the named item and counterbalancing positions. Score a pair as correct only if the named item is grasped first in both trials, over all scheduled valid pairs; report full pick-and-place success separately. As in the opening example, a fixed-side policy can score 50\% per trial but never pass a pair. Passing this test supports instruction grounding in the tested scenes, not general language understanding. An existing pick-and-place resource could be extended if it supports both paired scenes and first-grasp logging; the worked plan instead builds the test on the intended pilot station. The example evaluation plan is given in Appendix~\ref{app:sopexamples} (Example 1).

\paragraph{Task-first example: restaurant table bussing.} A service-robot team qualifying a bimanual system for bussing tables between seatings must clear the declared items into a bus tray within the turnaround deadline, without unsafe contact or a human finishing the job. Define full delivery at the deadline over all scheduled valid episodes, and report safety violations and human takeover separately: a high completion rate obtained through takeover fails the acceptance rule but would pass an opaque success rate. Log stage completion to diagnose failures. If the stage logs cannot distinguish a basic manipulation failure from a sequencing failure, add independently reset subtasks as a separate diagnostic control, outside qualification. To test recovery, run a separate condition in which a staff member returns an item at a declared stage only if enough time remains for a fixed recovery window. Report injection coverage, recovery among injected episodes, and delivery in each condition separately. Do not pool this rate with recovery after naturally occurring drops: policies encounter different failure distributions. The worked plan uses a mock restaurant station and schedules recovery trials separately; an existing chain protocol can inform the design without supplying the site's delivery and interruption rules. The resulting report distinguishes a delivery failure, a progress bottleneck, a recovery deficit, and a safety or staffing constraint. The completed evaluation design plan is given in Appendix~\ref{app:sopexamples} (Example 2).

\subsection{Build and lock the evaluation plan}
\label{sec:sops}
\begin{figure}[htbp]
\centering
\includegraphics[width=\linewidth]{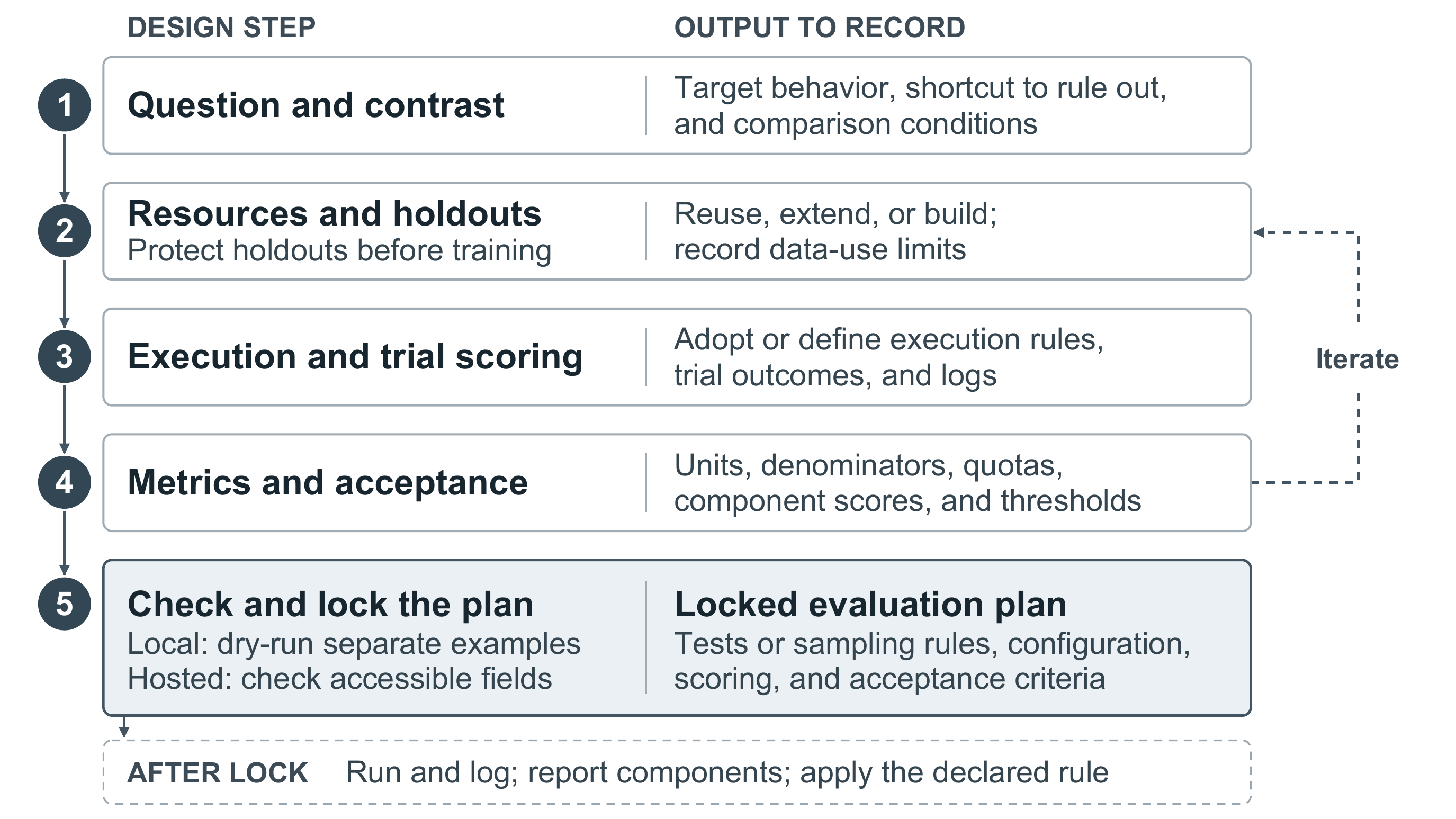}
\caption{Five steps for designing an evaluation before the scored run. Steps 2--4 may be revisited as resource, observation, and scoring requirements are reconciled. Step~5 locks the plan and records what was checked. An unchanged hosted benchmark uses the official protocol and only the checks the service permits.}
\label{fig:sopworkflow}
\end{figure}

Figure~\ref{fig:sopworkflow} shows the five design steps, and Table~\ref{tab:sopsteps} lists the inputs and outputs that make each step actionable. Table~\ref{tab:sops} supplies starting patterns for specific capabilities. The deliverable is a plan that a different operator could use without deciding what to count after seeing the results: it fixes the test set or sampling rules, the metric definitions, and the acceptance criteria. Where the purpose is diagnosis rather than pass/fail, specify how diagnostic outcomes will be read instead of inventing a pass threshold.

\begin{table}[htbp]
\centering\small
\caption{Five design steps. Each output is either specified locally or adopted by reference to an identified benchmark version.}
\label{tab:sopsteps}
\begin{tabularx}{\linewidth}{@{}p{32mm}YY@{}}
\toprule
Step and purpose & Inputs & Output to record \\
\midrule
1. Set the question and contrast & Application, target behavior, and decision to inform & Claim, alternative explanation, comparison conditions, and observations required \\
2. Choose resources and protect holdouts & Required contrast, candidate resources or assets, and available training records & Reuse, extend, or build; official split or eligible material; allowed training and adaptation; recorded exposure limits \\
3. Set execution and trial scoring & Selected resource, required observations, and accessible interface & Adopted or local reset, input, stop, and intervention rules; what counts as an outcome for one trial, when it is observed, and what to log \\
4. Set metrics and acceptance & Trial outcome definitions, available budget, and application requirements & Counting unit, numerator and denominator, quotas, component reports and any weights, and predeclared thresholds or diagnostic rules \\
5. Check and lock the plan & Draft plan, versioned settings, and available checks & Frozen suite, list, or sampling and replacement rules; settings, execution and scoring rules, acceptance criteria, and limits of the checks \\
\bottomrule
\end{tabularx}
\end{table}

Steps 2--4 can iterate. For instance, if the proposed paired metric cannot be computed from the available trial records, change the logging or resource rather than redefining paired success after the run. Protect holdouts before the training or checkpoint selection they constrain, but freeze the final test list or sampling rules only after execution and scoring requirements agree. For a local or modified setup, use a small dry run on separate examples to check resets, logs, and score calculations; keep those examples out of the scored run. Lock exclusion and replacement rules before the scored run, and do not replace valid failures. For an unchanged hosted benchmark, verify what is accessible: the pinned suite or track, submission configuration, and documented or observed return fields. Record backend details that cannot be checked; a submission check is not backend validation. If the service returns only final success, it cannot establish which object was selected first. Extend the test, switch resources, or narrow the claim rather than inventing a missing observation.

Recomputing already published scores is a separate analysis, not a new robot evaluation. Fix the source snapshot, inclusion and comparability rules, and recomputation method; draw conclusions only from the available fields. For a new evaluation, execution starts after the design is locked: run and log as declared, report components with their units and denominators, then apply the declared aggregation and acceptance rules. Appendix~\ref{app:sopexamples} shows how these choices appear in completed plans.

\begin{table}[htbp]
\centering\scriptsize
\caption{Capability-specific design patterns and candidate resources. These are starting points for the five-step SOP, not complete protocols or endorsements for unchanged reuse.}
\label{tab:sops}
\begin{tabularx}{\linewidth}{@{}p{24mm}p{30mm}p{30mm}YY@{}}
\toprule
Evaluation target & Test-set design & Success and denominator & Outcomes to report & Candidate resources \\
\midrule
Short single-goal completion & Independently reset episodes with one clear goal and fixed horizon & Binary goal predicate; all scheduled valid episodes & Success rate, failure reason, safety/intervention count & LIBERO, RoboCasa, RLBench \\
Instruction grounding & Within each pair, vary only the named object; balance positions across pairs & Paired correctness over valid pairs; first-selection accuracy and full success over valid trials & Selection accuracy, paired consistency, full success & LIBERO, RoboCasa, RLBench \\
Single-axis generalization & Hold out one axis at a time: object, position, task, scene, or composition & Same goal predicate across splits; report seen and unseen separately & Per-axis success, generalization gap, exposure and adaptation budget & LIBERO, RLBench, Meta-World, RoboCasa365 \\
Long-horizon execution & State-dependent chains with controlled lengths; preserve chain identity and first-failure position & Prefix and full-chain rates over all chains; step success conditional on reaching the step & Prefix distribution, mean prefix length, full-chain success & CALVIN, RoboCasa composites, BEHAVIOR activities \\
Single-factor robustness & Matched clean/perturbed pairs with one named disturbance at a time & Same success predicate per condition; all valid trials within each condition & Condition-wise success, absolute and relative drop; report joint changes separately & The Colosseum (single-axis tests), LIBERO-Plus, RoboTwin, VLA-Arena \\
Failure recovery & Predefined failure injection, fixed recovery window, retry and intervention rules & Recovery over injected trials, including early stops after injection; report injection coverage and delivery separately & Recovery success/time, retries, final completion, intervention cost & CALVIN or BEHAVIOR extensions \\
Delivery, efficiency, and safety & Fixed task goal plus declared time, action, compute, and safety budgets & Full delivery under constraints; never silently trade success for an opaque total & Success, time, actions, compute, violations, intervention, success--cost frontier & RoboCasa, BEHAVIOR, RoboDojo \\
Sim--real transfer & Matched task, target, interface, budget, and success predicate across domains & Paired simulation/real task set; do not substitute unmatched pools & Simulation and real success, transfer gap, ordering consistency & SIMPLER, RoboDojo \\
\bottomrule
\end{tabularx}
\end{table}

\paragraph{Unchanged hosted reuse.} Suppose a team needs the completion rate on a published task suite for an initial screen, not an instruction-grounding diagnosis. If the official suite and completion measure fit that question, the team adopts the official execution and scoring rules in step~3, and in step~4 sets its own screening threshold on the returned measure without changing the official score. In step~5 it locks the suite and track, checkpoint, permitted settings, and expected return fields. It records any undisclosed trial denominator or implementation detail and limits the claim accordingly. It neither constructs a new task list nor certifies the hidden execution.

\section{Discussion: Linking the Three Outputs}
\label{sec:discussion}
\subsection{From benchmark results to practical decisions}
The protocol and score analyses of Sections~\ref{sec:review} and~\ref{sec:semantics} can be read through three practical decisions, as summarized in Table~\ref{tab:applicationreading}. For a long-horizon workflow, CALVIN's prefix distribution shows where execution degrades, while full-chain completion remains the relevant delivery outcome. For an activity with meaningful intermediate states, BEHAVIOR-style partial satisfaction can identify progress bottlenecks, but a deployment decision still needs a complete-delivery outcome. For a system exposed to changing conditions, the RoboTwin clean/randomized components show why the application should state how those conditions matter before selecting an aggregate ranking.
\begin{table}[htbp]
\centering\small
\caption{Retrospective application reading of existing benchmark outcomes. The table maps a practical decision to an available diagnostic and the improvement question it can support; it does not introduce new measurements.}
\label{tab:applicationreading}
\begin{tabularx}{\linewidth}{@{}p{26mm}YYp{30mm}@{}}
\toprule
Practical decision & Available outcome & Diagnostic interpretation & Improvement question \\
\midrule
Can a workflow be completed reliably? & CALVIN prefix distribution and full-chain completion & Locates where performance decays while preserving the distinction between intermediate execution and delivery & Which subtask or state transition needs better control? \\
Is partial progress sufficient for the activity? & BEHAVIOR-style partial goal satisfaction and complete delivery & Separates progress bottlenecks from failure to finish the activity & Should the next intervention target planning, execution, or completion? \\
Which operating conditions should determine the comparison? & RoboTwin clean/randomized components and declared-weight sensitivity & Shows whether the conclusion depends on the relative importance assigned to conditions & Which conditions are application-critical, and should they be reported separately? \\
\bottomrule
\end{tabularx}
\end{table}

\subsection{When is a simple evaluation enough?}
Evaluation detail should be driven by the evaluation purpose, not by a default of maximal logging. A short binary test is sufficient when complete delivery under a clear predicate is the only decision of interest. Stage-level logging earns its cost when the reason for failure determines the next development step; a controlled recovery condition earns its cost when the ability to resume after failure is itself at issue. With a fixed trial budget, each additional condition leaves fewer trials per condition, so a compact contrast that rules out the key alternative explanation can be more informative than a broad panel that varies many factors at once. The same logic governs reuse: a single existing protocol is enough for a narrow, well-defined purpose, and complementary protocols become worth their maintenance and computation costs only when additional practical decisions require information the first does not supply.

Across the reviewed designs, the practical reporting unit is a protocol specification linked to its outcomes: capability claim, task contrast, training and adaptation exposure, execution rule, success event, measurement time, denominator, and aggregation rule. The three outputs connect these fields: the capability-centered framework defines them, the reporting guide explains their interpretation, and the five-step SOP turns them into a plan that specifies what will be run and how the results will be judged. The inventory and capability mapping in Section~\ref{sec:review} provide examples: perturbation axes and difficulty strata specify the evaluation object, restricted fine-tuning defines permitted training exposure, preference aggregation reports relative comparisons, and progress metrics are distinct from binary success. Quality and execution efficiency should likewise be compared for identified configurations rather than assembled from unmatched panels: inspected SmolVLA quality, timing, and fixed-time-yield panels do not establish complete trial/configuration pairing~\cite{smolvla}, and relative sim-to-real agreement, held-out-home progress, and deployment calibration are different external targets~\cite{simpler,pi05}.

\subsection{Overlap and boundaries relative to prior work}
The full-text audit \emph{What Are We Actually Benchmarking in Robot Manipulation?} covers shortcut solvability, statistical significance, creeping overfitting, data-source dependence, test-suite checkpoint selection, and closed-loop reproducibility~\cite{neighbor}. Its task-stratified paired Wald analysis and compatible-pairing variance envelope address inference under a fixed task-weight target. Claims of sharpness are relative to that nominal large-sample rule and compatibility set, not a finite-sample exact test.

Our public-mean analysis complements paired significance analysis by showing how component reporting interacts with a declared aggregation target. Task holdout and progress/efficiency reporting also have original-design precedents~\cite{rlbench,metaworld,behavior}. The present paper assembles these precedents into a capability-centered assessment framework, an evaluation design and reporting guide, and a resource-selection guide and five-step SOP.

\section{Limitations and Subsequent Work}
The review is purposive and relatively broad within its declared manipulation scope. It does not cover navigation, humanoid control, embodied reasoning, world-model evaluation, or safety certification. Retrospective inclusion, single-analyst coding, and incomplete candidate coverage limit prevalence claims. Version separation leaves some historical runtime identities unresolved.

The static cases focus on protocol interpretation and reported-score structure. Several success implementations, horizons, trial counts, input permissions, checkpoints, seeds, and selection-data relationships remain unresolved. These unresolved fields matter when the capability-centered framework is instantiated for a particular application, and should be recorded rather than inferred.

Future work is prioritized by whether it could change a core claim. Matched public trajectories could quantify temporal-success differences; complete configuration records could strengthen comparison eligibility; externally justified weights could test the decision value of aggregation sensitivity. A common cross-lineage defect would require the same precisely defined, applicable gap in independently derived designs, not a sum of unrelated reporting limitations.

The worked plans illustrate the SOP but do not validate it. A separate study could compare plans produced with and without the SOP for the same evaluation briefs, including both local design and hosted reuse. Reviewers could check whether another operator can follow each plan, whether the proposed metrics can be computed, and whether the claims stay within the available evidence; design time would measure the cost of using the SOP.

\section{Conclusion}
The central lesson is that an embodied manipulation evaluation should be designed around a named capability and a clear evaluation purpose: what a score can support depends on what the protocol varied, what it recorded, and how it summarized the outcomes. The protocol must connect the capability claim to the task variation, exposure, execution rules, success event, measurement boundary, denominator, component outcomes, and aggregation rule that make the result interpretable.

The sorting example illustrates the practical rule: a single-trial picking score can hide a fixed-side shortcut, while paired first picks test whether the robot responds to the named object. Full placement remains a separate outcome. Start with the decision and the mistaken inference the evaluation must rule out. Use those requirements to decide whether to reuse a benchmark, extend it, or build a new test. Check and lock the suite or sampling rules, scoring, and criteria for judging the results before the scored run. Report component outcomes before applying the declared rule, and use diagnostic outcomes to identify what to investigate next.

\bibliographystyle{unsrt}
\bibliography{references}

\appendix
\section{Reproducibility and Claim Traceability}
\label{app:reproduce}
This manuscript is a working draft and has not been submitted or publicly released. Citation records preserve the inspected versions and verified author metadata. Preprints are cited as such rather than silently replaced by conference versions; the RoboCasa365 web record does not establish individual authors or an original publication date.

The temporal register below covers the same 20 entries as Table~\ref{tab:inventory}, plus two separately marked context pages that do not enter the count. It is included for traceability rather than as evidence about model performance or benchmark quality. ``Latest update'' identifies the latest inspected paper, release, page, or source-declared artifact state; it is not an experiment or score date. Dates were checked on November~23, 2026 unless an earlier snapshot date is stated.

\begin{longtable}{@{}p{34mm}p{27mm}p{23mm}p{69mm}@{}}
\caption{Consolidated temporal register for benchmark protocols and resources.}\label{tab:temporal}\\
\toprule
Entry & Setting / type & Date marker & Latest update / inspected artifact \\
\midrule
\endfirsthead
\toprule
Entry & Setting / type & Date marker & Latest update / inspected artifact \\
\midrule
\endhead
\midrule
\multicolumn{4}{r@{}}{Continued on next page}\\
\endfoot
\bottomrule
\endlastfoot
LIBERO original~\cite{libero} & Simulation & 2023-06-05 & 2023-10-14 (v2); frozen \\
CALVIN~\cite{calvin} & Simulation & 2021-12-06 & 2022-07-13 (v4); frozen \\
SIMPLER~\cite{simpler} & Simulation & 2024-05-09 & 2024-05-09 (v1); frozen \\
RoboCasa RSS2024~\cite{robocasa} & Simulation & 2024-06-04 & 2024-06-04 (v1); frozen \\
RoboTwin 2.0~\cite{robotwin} & Simulation & 2025-06-22 & Official JSON source-declared 2026-11-15; unchanged at 2026-11-23 re-check \\
BEHAVIOR-1K original~\cite{behavior1k} & Simulation & 2024-03-14 & 2024-03-14 (v1); frozen \\
RoboCasa365~\cite{rc365,rc365paper} & Simulation & 2026-03-04 (arXiv v1) & Live page modified 2026-11-22; leaderboard rules tied to the inspected page \\
RLBench~\cite{rlbench} & Simulation & 2019-09-26 & 2019-09-26 (v1); frozen \\
Meta-World~\cite{metaworld} & Simulation & 2019-10-24 & 2021-06-14 (v2); frozen \\
The Colosseum~\cite{colosseum} & Simulation & 2024-02-13 & RSS 2024 proceedings paper (July 2024) \\
LIBERO-Plus~\cite{liberoplus} & Simulation & 2025-10-15 & v3, 2025-12-26 \\
LIBERO-PRO~\cite{liberopro} & Simulation & 2025-10-04 & v2, 2026-05-25 \\
VLA-Arena~\cite{vlaarena} & Simulation & 2025-12-27 & v4, 2026-08-07 \\
RoboCerebra~\cite{robocerebra} & Simulation & 2025-06-07 & v2, 2025-10-29 \\
RoboArena~\cite{roboarena} & Real robots & 2025-06-22 & v2, 2025-11-29 \\
RoboChallenge~\cite{robochallenge} & Real robots & 2025-10-20 & v1 \\
GM-100~\cite{gm100} & Real robots & 2026-01-16 & v1 \\
RoboDojo~\cite{robodojo} & Sim. and real & 2026-07-05 & v3, 2026-07-08 \\
ManiSkill3~\cite{maniskill} & Simulation platform & 2024-10-01 & Paper v2 inspected 2025-05-30; PyPI 3.0.1 released 2026-04-21; channels kept separate \\
LARY~\cite{lary} & Action representation & 2026-04-13 & v1 \\
\midrule
BEHAVIOR 2025 archive & Context only & Page-defined & Snapshot fixed 2026-11-20; kept separate from 2026 rules \\
BEHAVIOR 2026 live page & Context only & Page-defined & Snapshot fixed 2026-11-20; page modification observed 2026-11-22 \\
\end{longtable}

The register keeps publication/version metadata separate from task exposure, evaluation dates, and score provenance. The Colosseum entry records its first arXiv submission and the inspected RSS 2024 paper, checked on November~29, 2026; it does not enter the score reanalyses. For RoboCasa365, the arXiv date identifies the paper submission, not the first public release of the code, benchmark, or leaderboard. Table~\ref{tab:claims} lists the main claims with the class of inspected evidence behind each and the boundary of what it supports.

\begin{table}[htbp]
\centering\small
\caption{Core claims and evidence boundaries. Each claim is tied to the class of inspected evidence that supports it.}
\label{tab:claims}
\begin{tabularx}{\linewidth}{@{}p{24mm}YY@{}}
\toprule
Claim & Supporting evidence & Boundary \\
\midrule
Different evaluation objects & Original RLBench and Meta-World mode descriptions; pinned CALVIN chain source; earlier BEHAVIOR goal definition & Not a preferred-metric or universal-defect claim \\
Event/denominator cases & Pinned CALVIN and SIMPLER source versions; the earlier BEHAVIOR paper and supplement sections cited in Section~\ref{sec:semantics} & Static/definition facts, not score-linked runtime effects \\
Aggregation findings & Pinned official RoboTwin JSON and the fixed OpenVLA-OFT suite table, with deterministic recomputation & Fixed means, not significance, deployment mixtures or prevalence \\
Configuration mapping & One later paper's task panels and interfaces mapped against original resource descriptions & One purposive paper; unknown is not mismatch \\
Prior-work boundary & Targeted full-text reading of the neighboring audit & Targeted comparison, not exhaustive novelty certification \\
\bottomrule
\end{tabularx}
\end{table}

Table~\ref{tab:recent} records inspection limits for selected design examples separately from their setting and type.
\begin{table}[htbp]
\centering\small
\caption{Evidence inspected for selected design examples, none of which enters the score reanalyses.}
\label{tab:recent}
\begin{tabularx}{\linewidth}{@{}p{33mm}Y@{}}
\toprule
Entry & Evidence boundary \\
\midrule
LIBERO-Plus & Author-reported design and scores; no instance audit \\
LIBERO-PRO & Design description; protocol fields not statically inspected \\
VLA-Arena & Author-reported suite and task counts; no score linkage \\
GM-100 & Design description; metric formulas not independently verified \\
RoboCerebra & Design description; step statistics not independently verified \\
LARY & Representation evaluation design; no policy-score comparison \\
RoboArena & Pairwise collection procedure; aggregation not independently reproduced \\
RoboChallenge & Table30 design; leaderboard totals not independently verified \\
RoboDojo & Full-text inspection for the cited benchmark figures \\
\bottomrule
\end{tabularx}
\end{table}

\subsection{RoboTwin leaderboard rows and sensitivity checks}
Table~\ref{tab:rtentries} lists the 36 complete leaderboard result rows behind Table~\ref{tab:rtresults}. Each row reports scores on the same 50 tasks in both clean and randomized conditions. A row denotes a submitted result, not necessarily a distinct model. The snapshot was retrieved on November~18, 2026; the source declares an update date of November~15, 2026. Within each group of $n$ rows we compare $\binom{n}{2}$ unordered pairs; no pairs are formed across groups. The grouping uses reported metadata and does not establish checkpoint or budget parity.

\begin{table}[htbp]
\centering\small
\caption{All RoboTwin leaderboard result rows included in Table~\ref{tab:rtresults}, grouped by reported training setting and depth input. Names are as displayed in the snapshot; the asterisk distinguishes two separate rows.}
\label{tab:rtentries}
\begin{tabularx}{\linewidth}{@{}p{24mm}lrrY@{}}
\toprule
Training & Depth & Rows & Pairs & Leaderboard display names \\
\midrule
Co-training & No & 29 & 406 & 4D-WAM, AHA-WAM, Abot-M0, Awomo-0.6, CloudRobo-WM-Preview, CloudRobo-WM, Discrete Forcing, EWAM, EventVLA, FastWAM, GO-3 Nano Preview, GalaxeaVLA, GigaBrain-0.7, ME-Dex-1.0, MWA-Phoenix, OLA-Geo, PICA-WAM, PatchWAM, $\pi$0.5, SLA, Spatial Forcing, UniWAM, ViGAR, WorldLA, WorldScape Policy 2.0, X-VLA, X-WAM, Xiaomi Robotics-0, starVLA \\
Co-training & Yes & 2 & 1 & PrismWAM, PrismWAM* \\
Supervised fine-tuning & No & 4 & 6 & ACT, DP, RDT, $\pi$0 \\
Supervised fine-tuning & Yes & 1 & 0 & DP3 \\
\midrule
Total & & 36 & 413 & \\
\bottomrule
\end{tabularx}
\end{table}

\paragraph{RoboTwin sensitivity checks.} A same-reported-contributor metadata subset contains 64 pairs, with 22 full-domain and 11 restricted-domain reversals; contributor equality is not verification of runtime parity. Excluding the record with noninteger task percentages yields 385 pairs, 76 full-domain reversals, 309 dominance cases, and 28 restricted-domain reversals. The main analysis retains that record; integer percentages do not establish a common trial denominator.

The RoboTwin input SHA-256 is
\begin{quote}\small\url{bf926c5484250428e404a78390f3567cbbe51cdf9c25dac99c19c2bb01b8dd87}.\end{quote}
The official source is \url{https://robotwin-platform.github.io/data/robotwin_leaderboard.json}. The worked example in Section~\ref{sec:aggregation} corresponds to zero-based index 11 in the output pair array. The OFT table analysis fixes the input hash, version date, all 21 comparisons, and conditional rounding assumptions. The temporal register behind Table~\ref{tab:temporal} records arXiv submission histories re-checked on November~23, 2026, source-declared update fields, release-channel metadata, and HTTP byte-state observations, together with the unresolved SIMPLER repository activity (GitHub API rate-limited during the re-check). The registry behind Table~\ref{tab:recent} records the nine arXiv-verified 2025--2026 protocols, their inspected version metadata, the RoboDojo full-text inspection, and the secondary-source status of unverified counts. The WAM adoption counts quoted in Section~\ref{sec:recent} come from the pinned May~16, 2026 snapshot of the official leaderboard JSON.

The manuscript-number audit checks quantities derived here against the pinned inputs. Numbers quoted from other studies retain the evidence status reported in Table~\ref{tab:recent}; they are not independently reproduced. Exact-output, hash, and text-anchor checks establish software/material consistency only; they do not certify the authors' experiments, a formula interpretation, model performance, or novelty. Third-party raw PDFs, HTML, and score caches are not redistributed. A live URL plus hash does not guarantee future availability of the same bytes.

\section{Worked SOP Examples}
\label{app:sopexamples}
Both examples specify a test design, metrics, and acceptance criteria. Steps~1--4 supply the fields in the tables; the step~5 row explains what to check and lock before the scored run. These are worked designs, not executed experiments or validated thresholds. Values such as placement tolerances and contact limits must be set on site and recorded before either plan can be run.

\subsection{Example 1: pharmacy-style sorting pilot (capability-first entry)}
\textbf{Question and contrast (step 1).} A startup is piloting a station that sorts items into totes on voice command: an operator says ``put the amber bottle in the left tote,'' and two similar items sit within reach. Before full-task fine-tuning, the team wants to know whether the checkpoint picks the named item or merely favors one side. Test both commands from the same layout and swap item positions across layouts. Table~\ref{tab:sopex1} specifies the remaining steps.

\begin{table}[htbp]
\centering\small
\caption{Completed evaluation design plan for the sorting-pilot example (design pattern: instruction grounding), organized as (i) test-set design, (ii) metric definitions, and (iii) acceptance criteria. Budgets and thresholds are plausible starting values, to be re-fixed by the deploying team.}
\label{tab:sopex1}
\begin{tabularx}{\linewidth}{@{}p{40mm}Y@{}}
\toprule
Field & Declared value \\
\midrule
\multicolumn{2}{@{}l}{\textit{(i) Test-set design}} \\
Resource and holdouts (2) & Build on the pilot station: the required first-grasp event is available locally. Reserve eligible items and phrasings before pilot fine-tuning and keep them out of checkpoint selection. Use one fixed checkpoint with no evaluation-time adaptation; prior pretraining exposure is unknown \\
Execution and logs (3) & Reset to the same layout before each trial. Stop at placement or 30\,s; no human intervention. Check reachability and reset tolerances before a pair. Record scene and command IDs, target side, first-grasp item, placement, timeout, and invalid-start reason \\
Trial outcomes (3) & First-grasp success means that the first secured item matches the command; no grasp by the stop is incorrect. Placement success means that the named item reaches the specified tote by the stop \\
\midrule
\multicolumn{2}{@{}l}{\textit{(ii) Metric definitions}} \\
Quotas and metrics (4) & 12 item pairs $\times$ 5 layouts $\times$ 2 side assignments $=$ 120 trial pairs (240 trials); counterbalance command order. A pair passes only if both first grasps are correct. Divide passing pairs by 120; divide selection and placement successes by 240. Report first-grasp accuracy by target side (120 trials each) and item; no weighted total \\
\midrule
\multicolumn{2}{@{}l}{\textit{(iii) Acceptance criteria}} \\
Acceptance (4) & Proceed to full-task tuning only if paired correctness is at least 80\% and the absolute left/right first-grasp accuracy gap is at most 10 percentage points; otherwise investigate grounding before proceeding. Placement is diagnostic for this gate \\
\midrule
Check and lock (5) & Dry-run separate layouts; check repeatable resets and confirm that left-only picks give one correct trial and zero passing pairs. Lock the checkpoint, command and layout manifest, order, and rubric. Replace only invalid starts using prespecified, unexposed reserves in the same stratum; valid failures stay in the denominator \\
\bottomrule
\end{tabularx}
\end{table}

\textbf{What the plan prevents.} A fixed-left policy is correct on 120 of 240 trials but on zero pairs. Separate placement success distinguishes a correct first grasp followed by a dropped item from a grounding failure. The holdout claim covers controlled fine-tuning and checkpoint selection, not unknown pretraining exposure.

\subsection{Example 2: restaurant table bussing qualification (task-first entry)}
\textbf{Question and contrast (step 1).} A service-robot team must qualify a bimanual system for bussing restaurant tables: clear six items into a bus tray within four minutes without unsafe contact or a human finishing the job. Unassisted delivery under normal conditions governs qualification; a separate scripted interruption tests recovery without mixing it into the qualification rate. Table~\ref{tab:sopex2} specifies the remaining steps.

\begin{table}[htbp]
\centering\small
\caption{Completed evaluation design plan for the bussing-qualification example (design patterns: delivery under constraints and failure recovery), organized as (i) test-set design, (ii) metric definitions, and (iii) acceptance criteria. Budgets and thresholds are plausible starting values, to be re-fixed by the deploying team.}
\label{tab:sopex2}
\begin{tabularx}{\linewidth}{@{}p{40mm}Y@{}}
\toprule
Field & Declared value \\
\midrule
\multicolumn{2}{@{}l}{\textit{(i) Test-set design}} \\
Resource and holdouts (2) & Use the intended robot and a mock restaurant station. Reserve 10 layouts and their placements before training and checkpoint selection; use one fixed checkpoint without online adaptation \\
Execution and logs (3) & Reset before each episode. In the recovery condition, at the third distinct item's first tray placement, pause only if the policy clock is at or below 195\,s. Return that item to a preset spot, resume the clock, and start a 45\,s recovery window. This scripted action is not a takeover. Stop at 240\,s of policy time, or immediately on a safety violation or takeover. Log per-item tray times, interruption and resumption, safety events and takeovers \\
Trial outcomes (3) & Delivery means all six items in the tray at the deadline with no violation or takeover. Recovery means re-traying the returned item within 45\,s with no violation or takeover during that window; early termination during the window fails recovery \\
\midrule
\multicolumn{2}{@{}l}{\textit{(ii) Metric definitions}} \\
Quotas and denominators (4) & Per layout, schedule six main and three recovery-condition episodes (60 and 30 total). Report delivery separately over each condition; report injection coverage over all 30 and recovery over injected episodes only. If none were injected, recovery is unavailable. Do not pool natural drops \\
Component reports (4) & Report safety and takeover counts, stage completion, and the distributions of time to sustained completion and time to first re-traying, each conditional on its corresponding success. No weighted total \\
\midrule
\multicolumn{2}{@{}l}{\textit{(iii) Acceptance criteria}} \\
Acceptance (4) & Accept only if delivery is at least 90\%, there are zero safety violations, and takeover is at most 5\%, all over the 60 main episodes. Recovery is diagnostic only. These thresholds illustrate a site policy, not a general standard \\
\midrule
Check and lock (5) & On separate layouts, rehearse an eligible and a late trigger; check clock pause, event logs, and early-stop scoring. Set monitored contacts, force and duration limits before locking the layout and order manifest, checkpoint, and rubric. Keep valid early stops in their scheduled condition \\
\bottomrule
\end{tabularx}
\end{table}

\textbf{What the plan prevents.} A high raw clearing rate with frequent takeovers does not qualify the system. Read conditional recovery alongside injection coverage: a policy can recover well when tested but rarely reach the trigger. Stage logs locate a bottleneck but do not identify its cause; use separately reset subtasks if the distinction between isolated manipulation and sequencing matters.

\section{Versioned Context Outside the Protocol Review}
The BEHAVIOR 2025 archive and 2026 live pages were fixed on November~20, after the research target cutoff. They report 50/100 tasks and 10,000/20,000 demonstrations, respectively. The archived protocol has standard and privileged tracks; the inspected 2026 page describes one track without ground-truth segmentation. Default timeout descriptions differ, as do supported robot/controller choices. These observations show why year-specific task, access, and budget fields must be preserved; they do not establish a trend in policy performance or the historical state of the pages on November~18. The archived and live sources are kept separate rather than used to fill original BEHAVIOR-1K implementation fields.

\end{document}